# Moisture-State-Dependent Manipulation of Textile Materials through Imitation Learning with Contact Heat-Flow Sensing

Tomoya Koshi[1], Masaki Murooka[2,3], Taiki Nobeshima[1], Atsushi Takei[1], Yukiyasu Domae[2]

***Abstract*— Imitation-learning-based action generation has attracted attention for reducing the need to design task-specific action rules and motion sequences. To manipulate a wider range of objects, robots must adapt their actions to object states, such as the moisture state of textile materials, which is sometimes difficult to determine visually. Humans perceive wetness through thermal responses caused by heat transfer during contact; however, integrating heat-flow signals into imitation-learning policies has not been sufficiently studied. This study investigates moisture-state-dependent action generation through imitation learning using contact heat-flow sensing. A heat-flow sensing circuit was installed in a gripper, and the thermal responses of dry and wet textile materials were characterized to determine the sensing conditions. The heat-flow signal was added to the input of an ACT policy, and a moisture-state-dependent sorting task was evaluated. Heat-flow input increased successful placements from 39% to 57% and decreased incorrect-direction movements from 38% to 0% with two-camera input. Similar improvements were observed for a different textile type not included in the training data.**

## I. INTRODUCTION

In recent years, learning-based approaches have been widely investigated to enable robotic manipulation across diverse objects, tasks, and environments [1], [2]. In particular, imitation learning has been widely used to acquire manipulation policies from demonstrations, reducing the need to design task-specific action rules and motion sequences [3], [4], [5]. Imitation-learning approaches typically use images and robot states, such as joint and gripper positions, as policy inputs. To enable more dexterous manipulation, recent studies have incorporated tactile information, including contact force and pressure, into imitation-learning policies [6], [7], [8], [9]. 3D-ViTac combines visual and tactile information into a unified 3D representation and uses it with a diffusion policy, achieving higher task success rates than visual-input-only policies in bimanual manipulation [10]. TACT integrates visual and distributed whole-body tactile information into an Action Chunking with Transformers (ACT) policy, achieving higher success rates in whole-body manipulation of fragile objects than policies lacking either visual or tactile input [11]. These studies demonstrate the effectiveness of using tactile information in imitation-learning policies for dexterous manipulation.

This work was partially supported by JST CREST, Japan, Grant Number JPMJCR2553, and JST PRESTO, Japan, Grant Number JPMJPR2613.

[1]Sensing Technology Research Institute, National Institute of Advanced Industrial Science and Technology (AIST), Kashiwa, Chiba 277-0882, Japan.

[2]Artificial Intelligence Research Center, National Institute of Advanced Industrial Science and Technology (AIST), Koto-ku, Tokyo 135-0064, Japan.

[3]CNRS-AIST Joint Robotics Laboratory (JRL), IRL, Tsukuba, Ibaraki 305-8560, Japan.

To manipulate a wider range of objects, robots must often adapt their actions not only to an object’s position and shape but also to its state. Changes in moisture content can affect the physical properties of objects and require different manipulation actions. This is particularly relevant to textile materials, for which the appropriate handling or destination sometimes depends on their moisture state. For example, sheets and towels require additional drying in a clothes dryer, and an infant’s clothes need to be changed after absorbing sweat. When dry and wet textile materials have similar appearances, their moisture states are difficult to determine from images and conventional tactile information alone. Additional sensory information must therefore be acquired and integrated into the manipulation policy to enable state-dependent manipulation. Humans perceive wetness through thermal responses caused by heat transfer during contact, together with tactile information [12], [13]. Previous studies have used thermal sensing in robotic hands for material identification rather than moisture-state detection [14], [15], [16]. One such study used a temperature-controlled gripper equipped with a heat-flow sensor to classify visually identical objects with different internal materials by exploiting differences in thermal conductivity [17]. Similarly, changes in thermal conductivity with moisture content can alter the thermal response of textile materials [18]. This suggests that contact heat-flow sensing may enable a robot to distinguish between dry and wet textile materials. However, integrating heat-flow signals into imitation-learning policies for moisture-state-dependent action generation remains insufficiently explored.

This study investigates the generation of state-dependent manipulation actions by an imitation-learning policy provided with contact heat-flow signals that vary with the dry and wet states of textile materials, together with images and robot states. First, a heat-flow sensing circuit was designed and installed in a gripper, and the magnitude and temporal response of moisture-dependent heat-flow signals were characterized to determine the sensing conditions used in the subsequent imitation-learning experiments. The sensor response was theoretically described using a simplified thermal model and measured under different moisture states and heating temperatures using materials with different textile structures. The heat-flow signal was then added to the state input of the imitation-learning policy, and real-robot experiments were conducted with and without heat-flow input. To examine the contribution of heat-flow input under different visual input conditions, the two camera configurations (the front and hand cameras and the front camera alone) were also compared, considering the possible contribution of vision to sorting. Furthermore, the trained policies were applied to a textile material that was not included in the training data, whose different textile structure can lead to differences in visual appearance and heat-flow response, to examine whether the learned moisture-dependent heat-flow relationship could support action generation for this material.

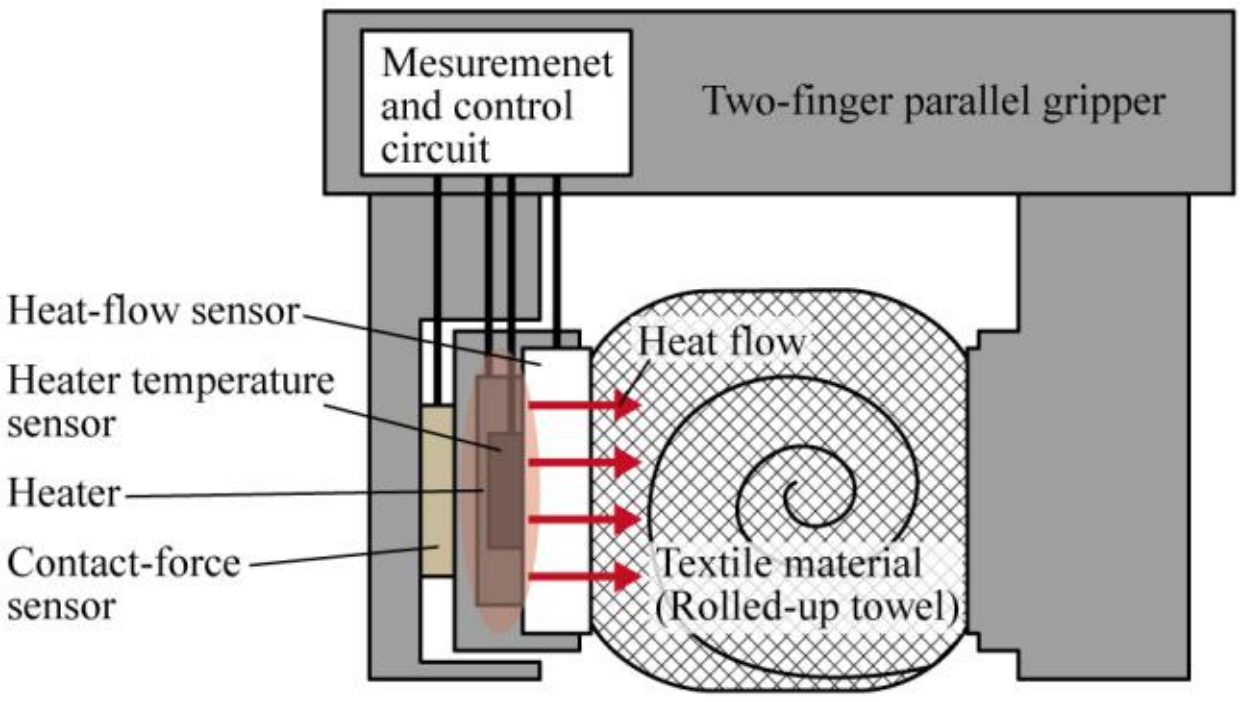

Fig. 1. Principle of identifying the moisture state of textile materials using contact heat-flow sensing at the gripper tip.

The main contributions of this study are the development of a gripper with contact heat-flow sensing, the characterization of thermal responses associated with the dry and wet states of textile materials, and the demonstration of moisture-state-dependent action generation through imitation learning using contact heat-flow signals.

## II. CHARACTERIZATION OF CONTACT HEAT-FLOW SENSING

### *A. Sensing Principle and Thermal Response Modeling*

Fig. 1 illustrates the principle of moisture-state identification in textile materials using contact heat-flow sensing. A rolled-up dry or wet towel, used as an example of a textile material, is grasped by a gripper. A heat-flow sensor is installed on the outermost surface of the gripper, and the inside of the gripper is maintained at a constant temperature higher than that of the textile material using a heater. A contact-force sensor is also embedded to detect contact with the material. A thermoelectric module that generates a voltage corresponding to the temperature difference between its two surfaces owing to the Seebeck effect is used as the heat-flow sensor. When the material is grasped, heat transfer occurs from the inside of the gripper to the material, and the sensor output varies depending on its moisture state.

Heat transfer during contact is influenced by the initial temperature difference and the thermal resistance of the material [19]. Assuming steady-state conditions, constant temperatures inside the gripper and in the textile material, and negligible heat loss to the surroundings, the heat flow through the sensor, $Q$, is expressed as

$$Q = \frac{T_{\mathrm{in}} - T_{\mathrm{m}}}{R_{\mathrm{s}} + R_{\mathrm{m}}} \tag{1}$$

where $T_{\mathrm{in}}$ and $T_{\mathrm{m}}$ are the temperatures inside the gripper and of the material, respectively, and $R_{\mathrm{s}}$ and $R_{\mathrm{m}}$ are the thermal resistances of the heat-flow sensor and the effective thermal resistance of the material, respectively. Additionally, $R_{\mathrm{m}}$ is expressed as follows:

$$R_{\mathrm{m}} = R_{\mathrm{c}} + \frac{L}{kS} \tag{2}$$

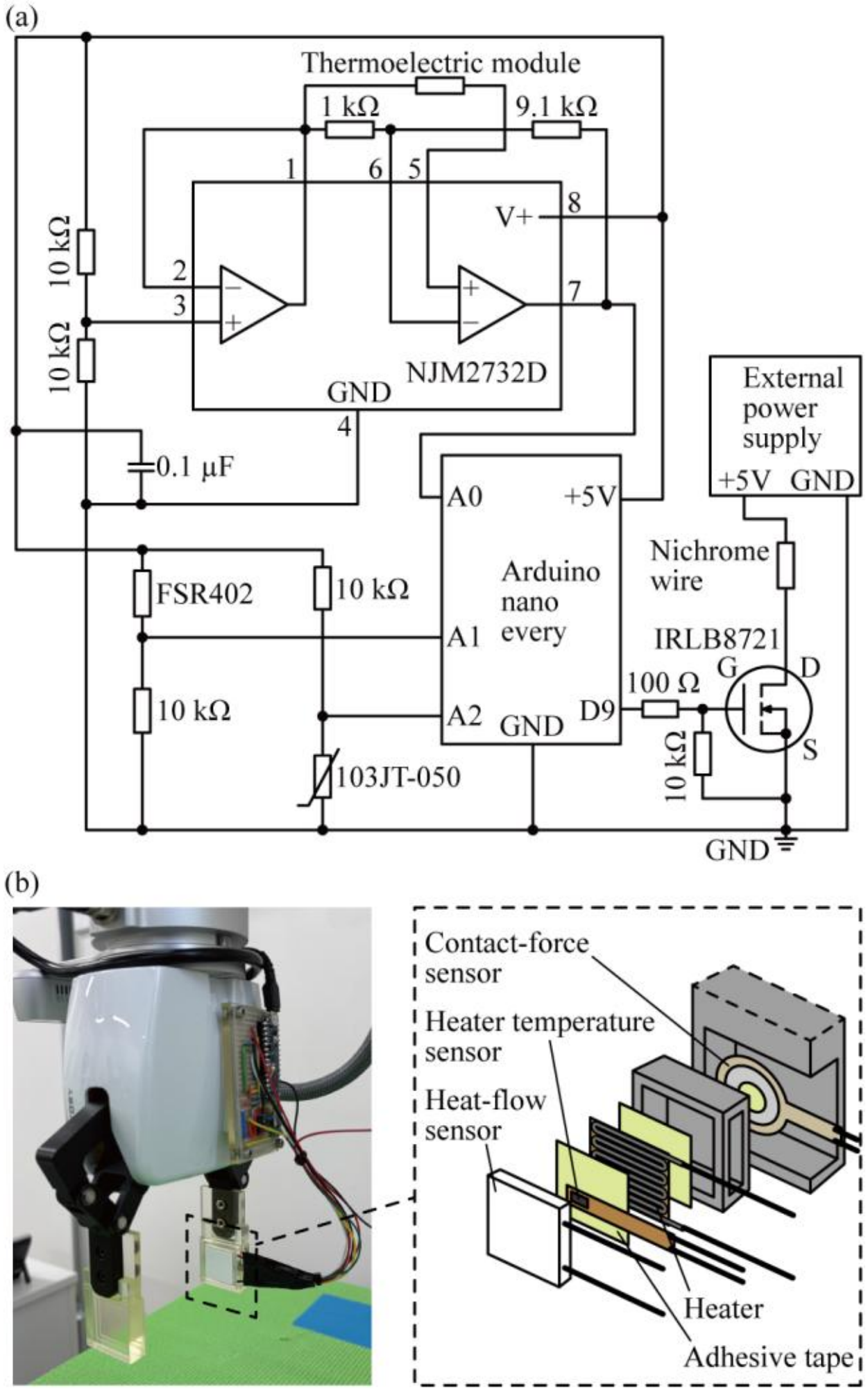

Fig. 2. (a) Circuit diagram for heat-flow sensing. (b) Mounting of the heat-flow sensing circuit on the robotic gripper.

$R_{\mathrm{c}}$ is the contact thermal resistance between the heat-flow sensor and the material, and $L$, $k$, and $S$ are the characteristic length, thermal conductivity, and characteristic area of the material, respectively. Here, $L$ and $S$ are assumed to be approximately constant. At room temperature, the thermal conductivities of air and water are approximately 0.026 and 0.60 W/(m·K), respectively. When the textile material becomes wet, water replaces some of the air within its structure, increasing its effective thermal conductivity. According to (1) and (2), an increase in $k$ due to moisture decreases $R_{\mathrm{m}}$ and increases $Q$. Moisture can also alter the contact conditions and may decrease $R_{\mathrm{c}}$. These considerations suggest that the dry and wet states produce different heat flows and sensor outputs. This approximation also indicates that increasing the temperature difference between the inside of the gripper and the material increases the difference in sensor output between the dry and wet states.

The steady-state model described above is used only to qualitatively explain the effect of moisture on heat flow, rather than to describe the transient response. The actual sensor output varies over time, including a rise after contact. The heat-flow sensor output, $H(t)$, is approximated by the following exponential function:

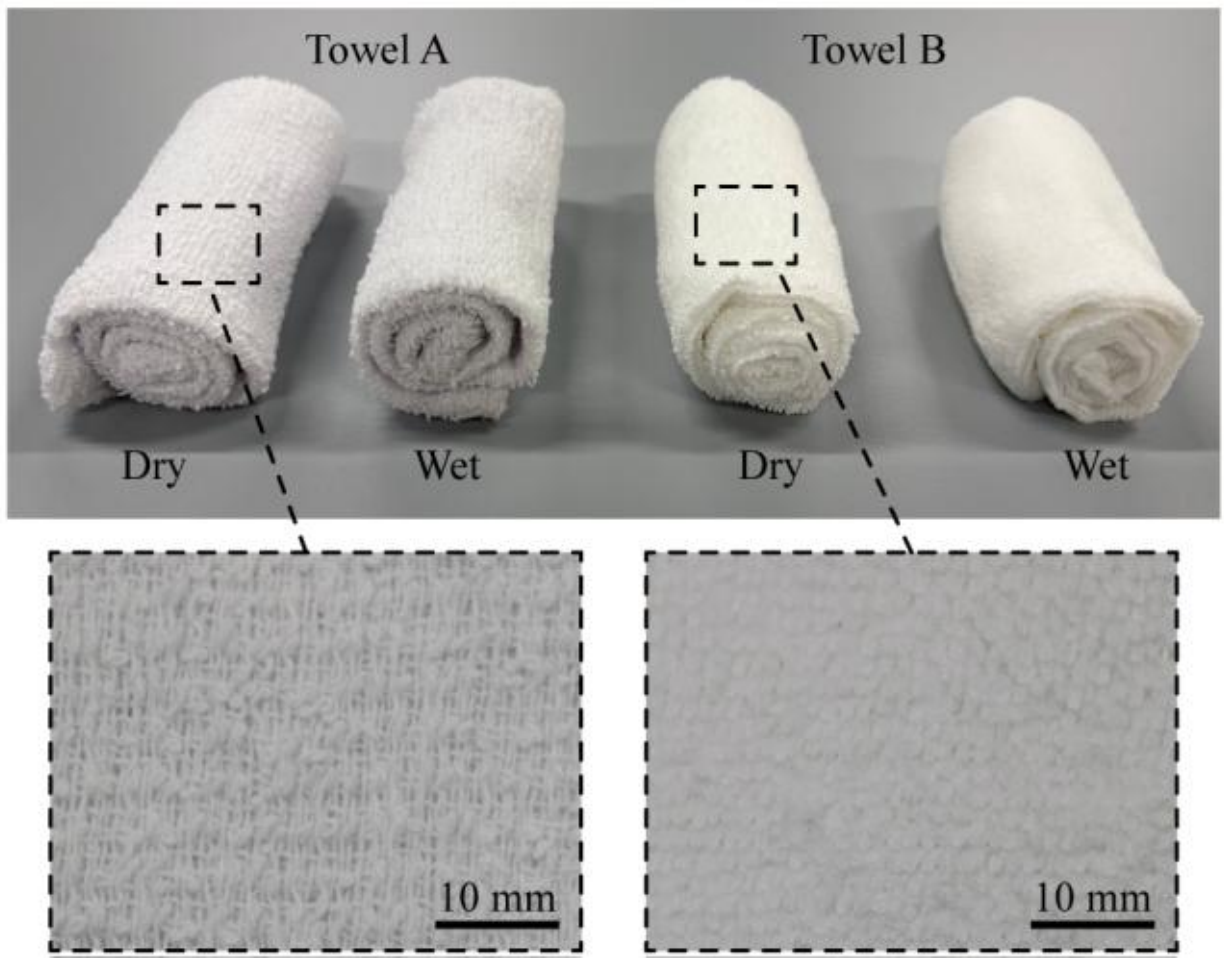

Fig. 3. Towels used for heat-flow sensing characterization: Towel A with a coarse weave and Towel B with a fine weave.

$$H(t) = H_0 + A\,(1 - e^{-t/\tau}) \tag{3}$$

where the time of initial contact is defined as $t = 0$ (s), $H_0$ is the initial output, $A$ is the response amplitude, and $\tau$ is the time constant obtained by fitting. (3) is used as an empirical approximation to describe the rise and tendency toward saturation of the sensor output.

## *B. Implementation of Heat-Flow Sensing in the Gripper*

The heat-flow sensing circuit diagram is shown in Fig. 2(a). A commercially available thermoelectric module (20 mm × 20 mm × 4 mm), a negative temperature coefficient thermistor (103JT-050, Semitec), and a force-sensitive resistor (FSR402, Interlink Electronics) were used as the heat-flow sensor, temperature sensor, and contact-force sensor, respectively. The heater was prepared from a 0.26-mm-diameter nichrome wire bent into a serpentine pattern with a total length of approximately 190 mm in the heating area. The heat-flow sensor output was amplified by a factor of 10.1 and offset by a 2.5 V reference voltage. The heater was driven by pulse-width modulation through a MOSFET using an external 5 V power supply. An Arduino Nano Every was used for sensor data acquisition and heater control, and sensor signals were digitized and transmitted to a control computer via serial communication. For the heat-flow signal, the digitized sensor output was used directly as raw 10-bit ADC values (0–1023) without conversion to an absolute heat-flow value. The circuit was assembled on a 47 mm × 72 mm prototyping board and mounted on the dorsal side of the gripper, as shown in Fig. 2(b). Sensors were mounted on the gripper tip using 3D-printed holders to which the components were bonded using 0.13-mm-thick double-sided adhesive tape.

## *C. Evaluation Method for Thermal Response Characteristics*

The towels shown in Fig. 3 were used as textile materials in the evaluation. A coarse-textured towel and a fine-textured towel were designated as Towel A and Towel B, respectively, and samples in dry and wet states were prepared for each towel. Although both towel types were white, they differed in surface texture and thus in visual appearance. Towel B was used to evaluate the applicability of the trained policy to an unseen towel type. Dry towels were kept in the experimental environment (25°C and 60% relative humidity) and used without further treatment. Wet towels were prepared by wetting the dry towels with tap water, wringing them by hand, and leaving them in the same environment for approximately 1 hour. The water content, estimated from the mass increase relative to the dry state, was 55% for Towel A and 52% for Towel B.

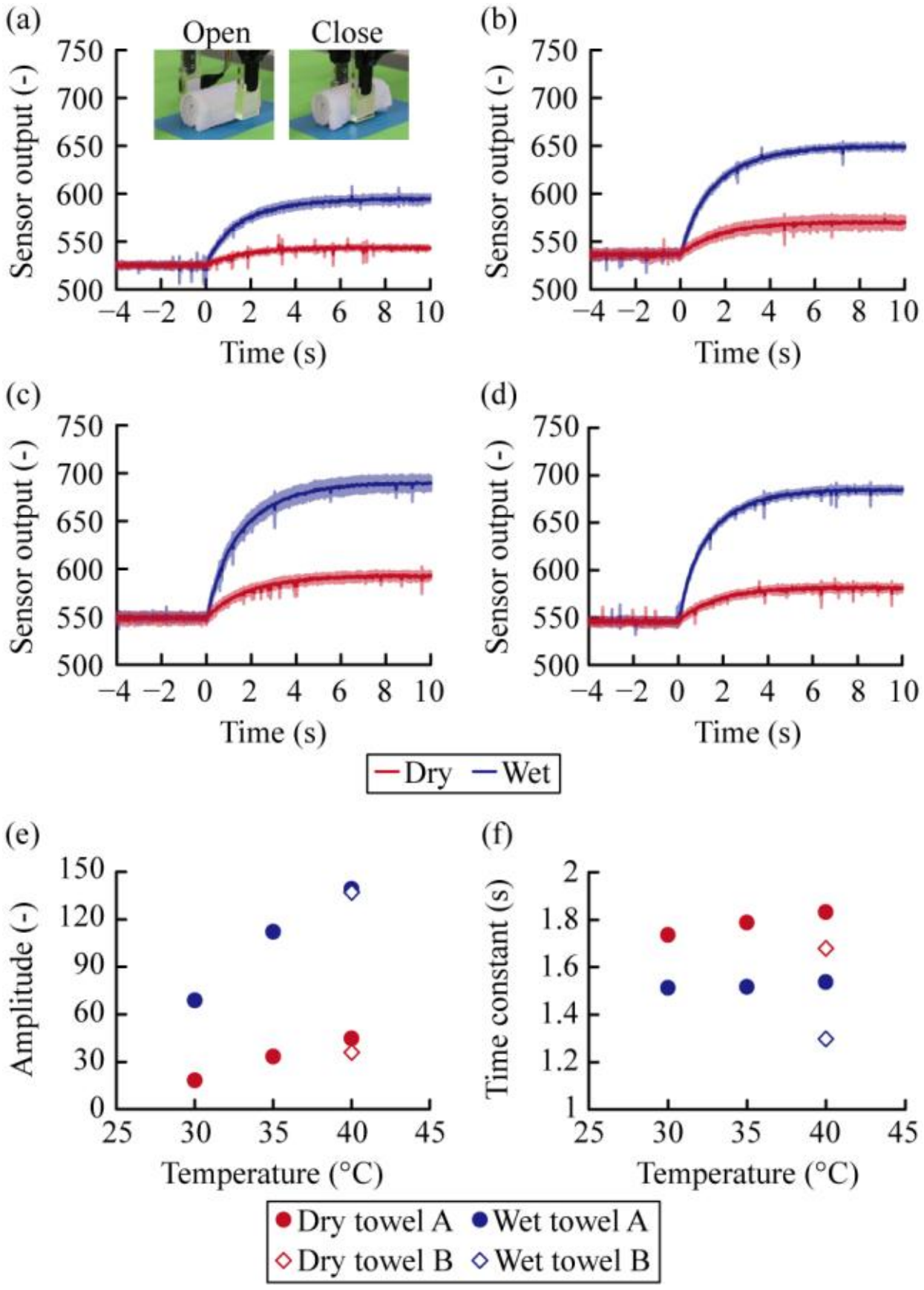

Fig. 4. Heat-flow sensor outputs before and after contact with (a) Towel A at internal temperatures of 30 °C, (b) 35 °C, and (c) 40 °C, and (d) Towel B at an internal temperature of 40 °C. Sensor outputs are expressed in raw ADC counts. (e) Response amplitudes and (f) effective time constants obtained by exponential fitting.

The gripper was manually controlled, and heat-flow signals during contact with a rolled-up towel placed on a table were measured. For Towel A, the internal gripper temperature was set to 30, 35, and 40°C to investigate the effect of heating temperature on the thermal responses in the dry and wet conditions. For Towel B, the temperature was set to 40°C to evaluate the effect of towel structure. Five measurements were performed for each condition. The measured signals were aligned by setting the onset of contact to $t = 0$, and the mean and standard deviation were calculated. The mean waveform was fitted using (3) to determine the response amplitude and time constant.

## *D. Thermal Response Characteristics of Dry and Wet Textile Materials*

Figs. 4(a)–(c) show the thermal responses of Towel A at internal gripper temperatures of 30, 35, and 40°C. Under both

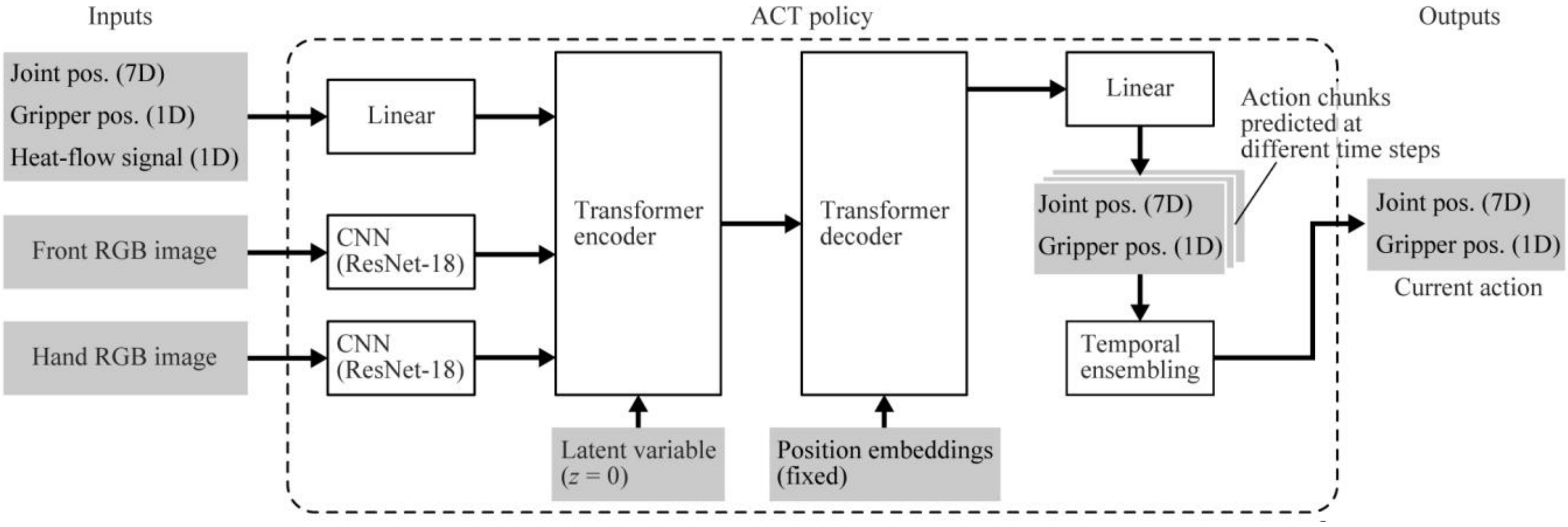

Fig. 5. Overview of the action-generation system.

dry and wet conditions, the output increased after contact, with a larger increase observed under the wet condition. As shown in Fig. 4(e), the difference in response amplitude between the dry and wet conditions increased with heating temperature, qualitatively consistent with the simplified thermal model in (1) and (2). Fig. 4(f) shows that the wet condition consistently exhibited shorter time constants than the dry condition, while the effect of heating temperature was relatively small. At 40°C, although Towel B had a different textile structure from Towel A, its response amplitudes were nearly identical to those of Towel A (Figs. 4(d) and (e)). Its time constants were slightly shorter than those of Towel A (Fig. 4(f)). The nearly identical response amplitudes under wet conditions may partly reflect the similar water contents of Towel A and Towel B (55% and 52%, respectively). Because the largest amplitude difference was obtained at 40°C within the examined temperature range, the internal gripper temperature was set to 40°C in the subsequent action-generation experiments. Based on the measured time constants, the contact duration was set to approximately 3 s to provide sufficient time for the heat-flow response to develop before the towel was moved. These time constants characterize the response of the overall contact system rather than the thermal properties of the towel alone.

## III. Moisture-State-Dependent Manipulation Through Imitation Learning

### *A. Action-Generation System*

The configuration of the action-generation system is illustrated in Fig. 5. ACT was used as the action-generation policy and trained using demonstrations [3]. At each time step, the policy inputs included the current seven-dimensional joint-position vector of the robot arm, one-dimensional gripper position, and one-dimensional heat-flow sensor output. The resulting nine-dimensional vector was normalized and transformed into a feature vector using a linear layer. Image features were also extracted from RGB images captured by the front and hand cameras using a convolutional neural network (ResNet-18) [20]. The state and image features were fed into the Transformer encoder. The Transformer decoder and an output linear layer predicted an action chunk consisting of a sequence of target positions over 100 time steps. The output at each time step was eight-dimensional, comprising seven target joint positions for the robot arm and one target position for the gripper. During execution, temporal ensembling determined the target-position command sent to the robot by taking a weighted average of predictions for the current time step from action chunks predicted at different time steps.

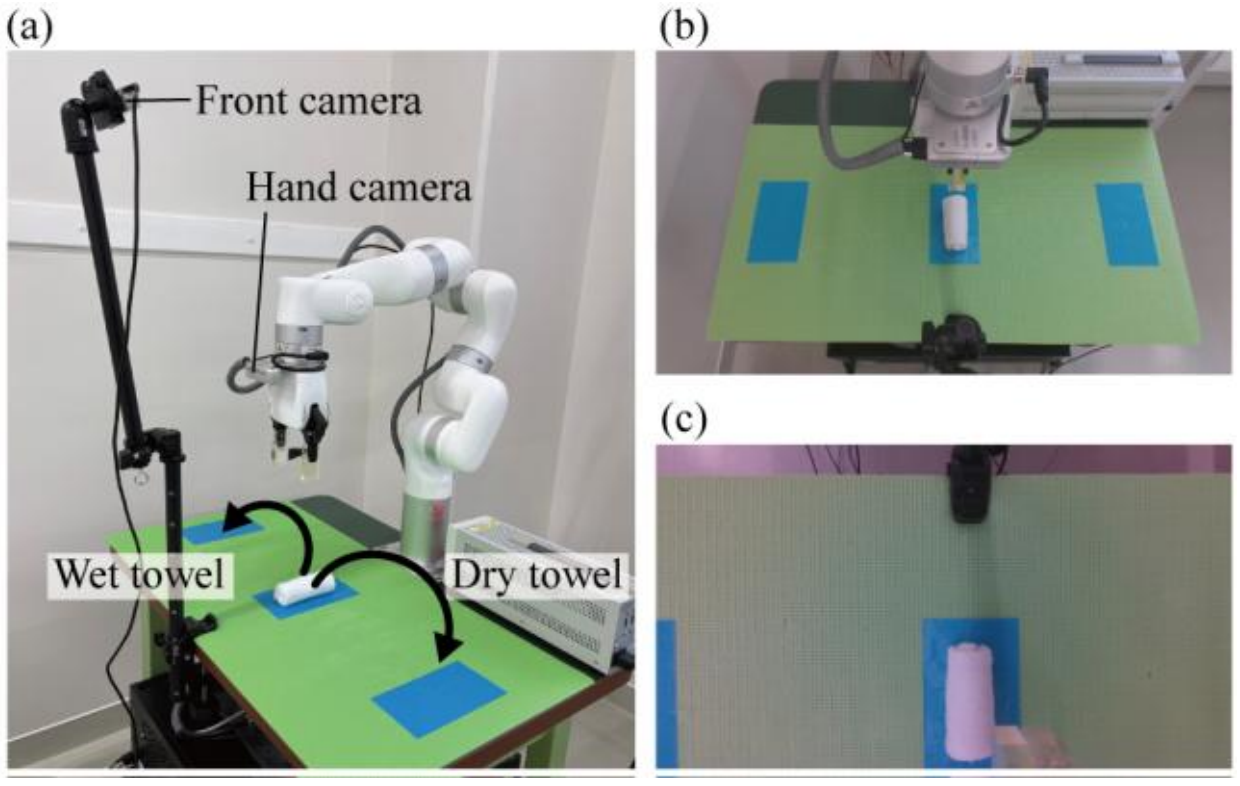

Fig. 6. (a) Experimental setup for the towel-sorting task and images captured by the (b) front and (c) hand cameras.

### *B. Task, Policy Training, and Evaluation Methods*

The experimental setup is shown in Fig. 6. A seven-degree-of-freedom robot arm (xArm 7, Ufactory) with a gripper featuring contact heat-flow sensing was mounted on a worktable. A front camera and a hand camera (D435, Intel) were installed to observe the workspace and the area around the gripper, respectively. The task was to grasp a rolled-up towel placed at the center of the workspace and sort it into the designated area on the right if it was dry or that on the left if it was wet. Each designated area was approximately 100 mm × 180 mm, and the center-to-center distance between the two areas was approximately 350 mm. During the demonstrations, contact with the towel was maintained for approximately 3 s after grasping, followed by the sorting motion.

Data collection, policy training, and action generation on the physical robot were conducted using a system based on RoboManipBaselines, an open-source software framework for the entire imitation-learning pipeline [21]. The system was extended to acquire heat-flow signals and incorporate them into the policy inputs. Training data were collected using only Towel A by teleoperating the robot with a 3D mouse (SpaceMouse, 3Dconnexion). Demonstrations under the dry and wet conditions were recorded in alternating order, and the towel was refolded before each trial. This procedure was used to reduce the likelihood that the policy would associate the moisture state with the recording order or a particular folding configuration. Of the 60 collected episodes, 57 were used for training and three for validation. The policy was trained for 1,000 epochs with a batch size of eight.

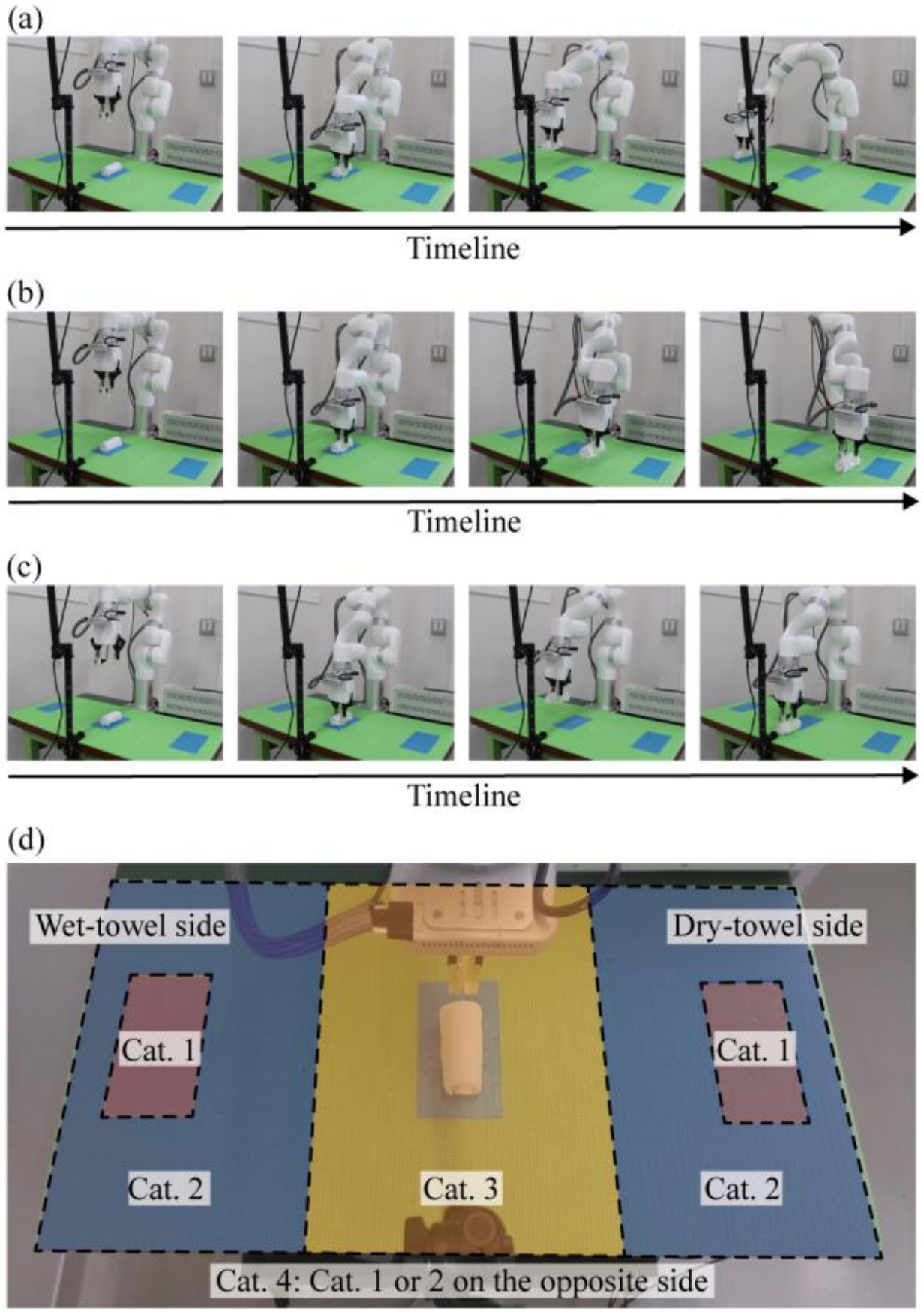

Fig. 7. Examples of task outcomes: (a) successful sorting of a wet towel (Cat. 1), (b) movement of a dry towel in the correct direction without reaching the designated area (Cat. 2), and (c) incomplete movement with the towel remaining near the center (Cat. 3). (d) Categorization based on the towel’s final position.

To examine the contribution of heat-flow input under different visual input conditions, four input conditions were compared: the front and hand cameras or the front camera alone, each with and without heat-flow input. Five models were trained for each condition using different random seeds. Each model was evaluated over 20 trials, resulting in 100 trials per condition. For Towel A, a different towel of the same product from that used for training was used for evaluation. Towel B was then evaluated using the same trained models without additional training. During repeated trials, wet towels were periodically rewetted to maintain their moisture state. After handling a wet towel, the gripper surface was allowed to dry for several minutes before subsequent trials, with the heat-flow sensor output monitored to confirm stabilization.

### *C. Action-Generation Results*

Figs. 7(a)–(c) show representative examples of the generated actions. The trials were classified based on the

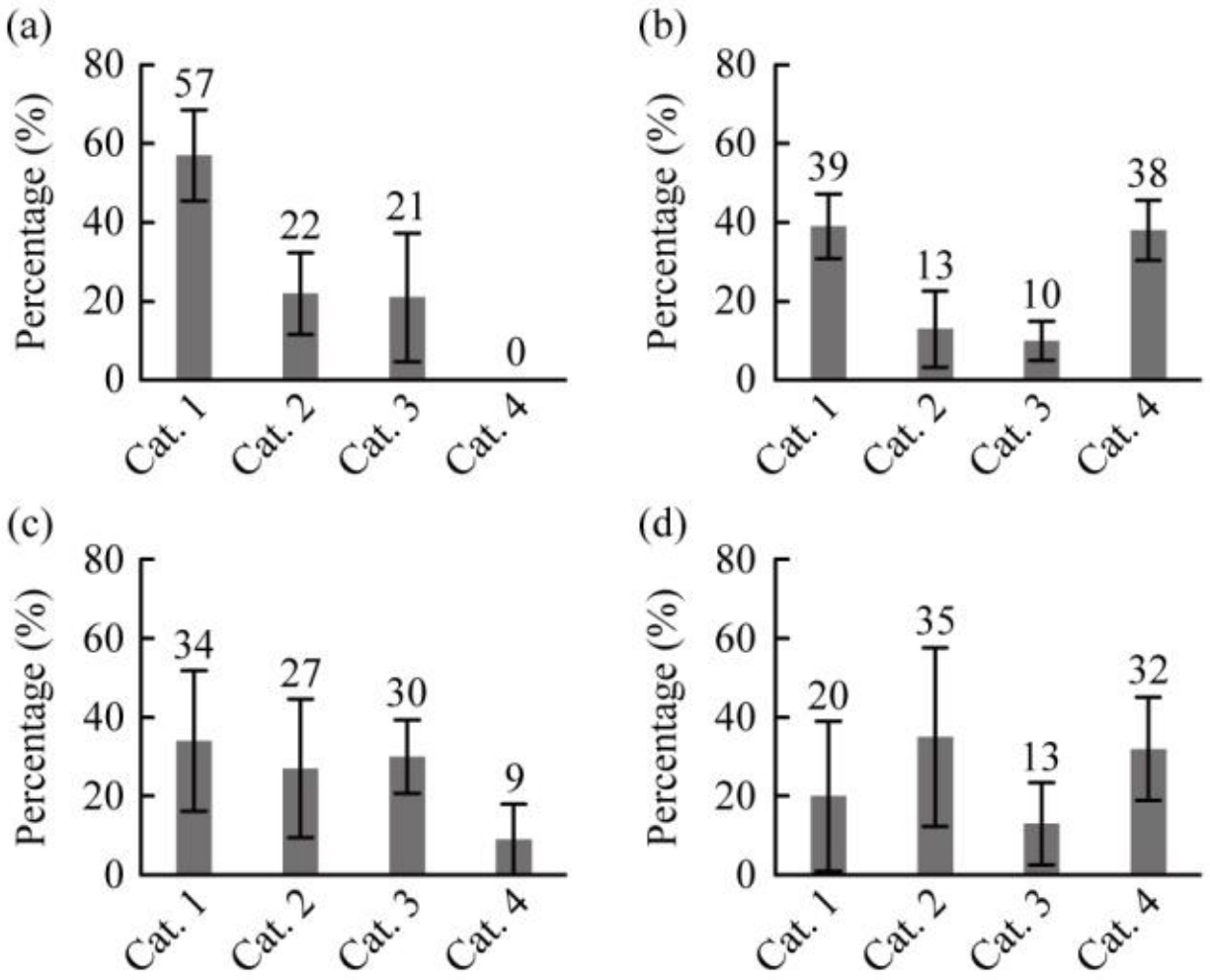

Fig. 8. Action-generation results for Towel A shown as the percentage of trials in each outcome category, using (a) the front and hand cameras with heat-flow input, (b) the front and hand cameras without heat-flow input, (c) the front camera with heat-flow input, and (d) the front camera without heat-flow input. The numbers above the bars indicate the mean values.

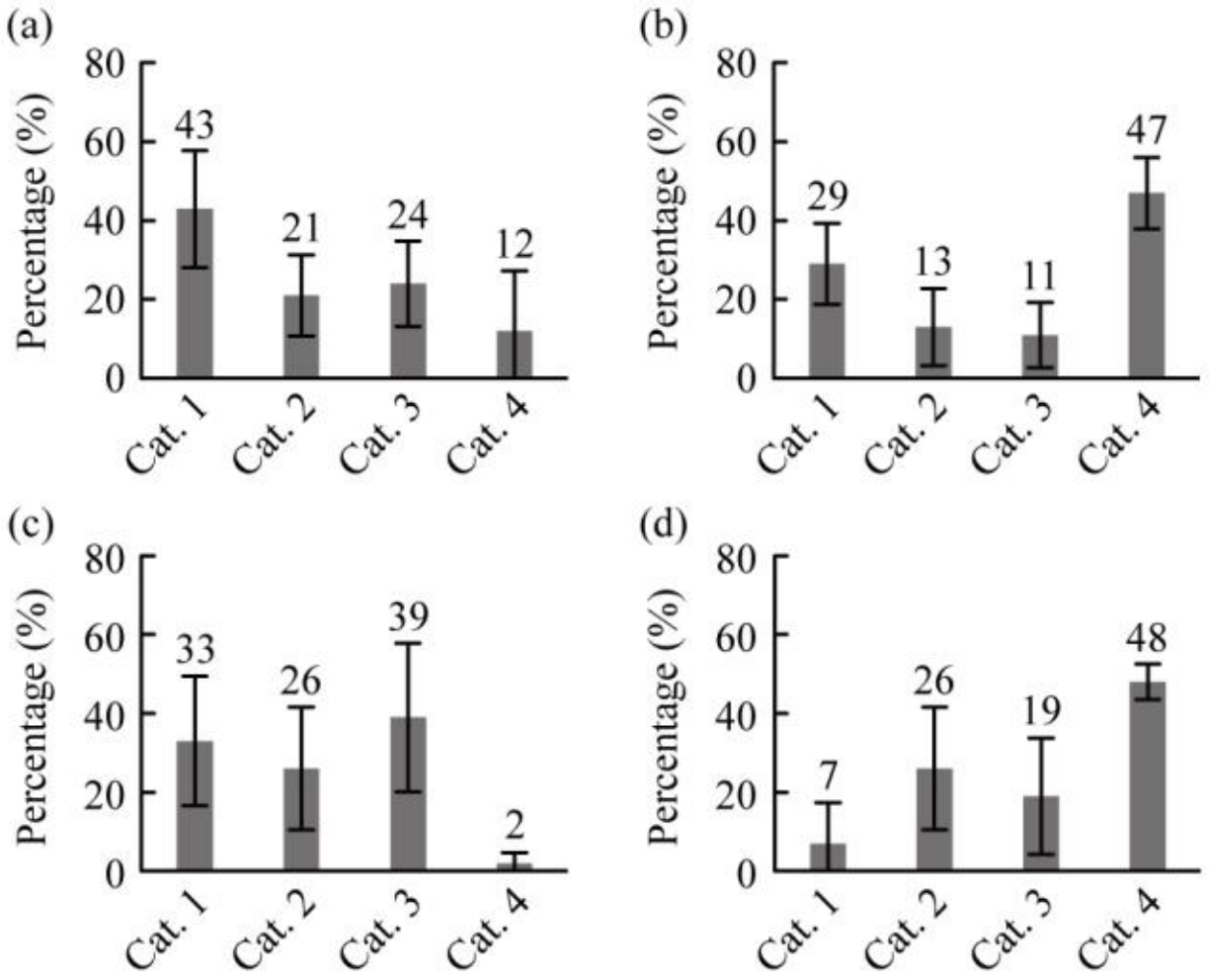

Fig. 9. Action-generation results for Towel B shown as the percentage of trials in each outcome category, using (a) the front and hand cameras with heat-flow input, (b) the front and hand cameras without heat-flow input, (c) the front camera with heat-flow input, and (d) the front camera without heat-flow input. The numbers above the bars indicate the mean values.

towel’s final position into four categories: successful placement within the designated area (Cat. 1, Fig. 7(a)); movement in the correct sorting direction without successful placement (Cat. 2, Fig. 7(b)); incomplete movement toward the sorting destination, such as remaining near the center (Cat. 3, Fig. 7(c)); and movement in the opposite direction (Cat. 4). The percentage of trials in each category was calculated using the classification regions shown in Fig. 7(d).

Figs. 8(a)–(d) show the evaluation results for Towel A. For both camera configurations, adding heat-flow input increased the mean percentage of Cat. 1 by 18 percentage points (from 39% to 57%) with both cameras and 14 percentage points (from 20% to 34%) with the front camera alone. Heat-flow input also decreased the mean percentage of Cat. 4 by 38

percentage points (from 38% to 0%) with both cameras and 23 percentage points (from 32% to 9%) with the front camera alone. In particular, no Cat. 4 trials were observed when both cameras and heat-flow input were used. The decrease in Cat. 4 did not always result in a corresponding increase in Cat. 1, as some trials were classified as Cat. 2 or Cat. 3. The mean percentage of Cat. 1 was generally higher when both the front and hand cameras were used than when only the front camera was used.

Figs. 9(a)–(d) show the evaluation results for Towel B. For both camera configurations, adding heat-flow input increased the mean percentage of Cat. 1 by 14 percentage points (from 29% to 43%) with both cameras and 26 percentage points (from 7% to 33%) with the front camera alone. Heat-flow input also decreased the mean percentage of Cat. 4 by 35 percentage points (from 47% to 12%) with both cameras and 46 percentage points (from 48% to 2%) with the front camera alone. Thus, heat-flow input also supported sorting-direction selection and increased successful placement for a towel type not used during training. The mean percentage of Cat. 1 was generally lower for Towel B than for Towel A under the corresponding input conditions.

### *D. Discussion*

The results suggest that visual and heat-flow information played complementary roles in the towel-sorting task. The higher mean percentage of Cat. 1 when both cameras were used suggests that close-range visual information from the hand camera, including information about the towel’s appearance and deformation, may have contributed to successful placement. The front camera may also have captured the overall appearance and deformation of the towel. In contrast, the decrease in Cat. 4 with heat-flow input under both camera configurations suggests that contact heat-flow information supported sorting-direction selection according to the moisture state. Further analysis of predicted actions by varying only the heat-flow input would help clarify how heat-flow information contributes to sorting-direction selection. Because the policy was trained using only Towel A, the generally lower percentage of Cat. 1 for Towel B may have resulted from differences in appearance and deformation behavior between the towel types. The increase in Cat. 1 and decrease in Cat. 4 with heat-flow input for Towel B suggest that moisture-state-dependent action generation was maintained to some extent for an unseen towel type.

One possible cause of the incomplete movements classified as Cat. 2 and Cat. 3 is the mixing of predictions through temporal ensembling. If predictions made before contact or before sufficient thermal-response development indicate a different sorting direction from later predictions, averaging them for the same future time step may generate intermediate target joint positions. The contributions of individual action chunks were not analyzed in this study, and verification would require recording the predicted action chunks before and after contact and comparing different temporal-ensembling conditions.

The policy received the current heat-flow value together with images and robot states at each time step, rather than a sequence of past heat-flow values. These results suggest that this simple input configuration can provide useful information for moisture-state-dependent manipulation. Whether explicitly incorporating the heat-flow history would further improve performance remains to be investigated. Beyond moisture-state-dependent manipulation, heat-flow input may also support material-dependent action generation, building on previous studies of material identification using thermal sensing [17].

Heat-flow signals may be affected not only by moisture state but also by the initial object temperature, contact pressure, and contact duration [22]. The effectiveness of heat-flow input under variations in these conditions was not evaluated in this study. Further evaluation would help clarify how these factors influence moisture-state-dependent manipulation. Additionally, the heat-flow response may depend on the contact area between the sensor and the object. Although sufficient contact was obtained with the soft towels used in this study, objects that do not conform to the planar sensor may produce less stable measurements. A stretchable thermoelectric module that can conform to curved surfaces may provide an approach to improving contact stability [23], [24].

## IV. CONCLUSION

We investigated moisture-state-dependent action generation through imitation learning using contact heat-flow sensing. A heat-flow sensing circuit was installed in a gripper, and the thermal responses of dry and wet towels were characterized under different heating temperatures and textile structures. Wet towels exhibited larger response amplitudes and shorter time constants than dry towels, with the amplitude difference increasing with heating temperature. Based on these results, a gripper temperature of 40°C and a contact duration of approximately 3 s were selected. The heat-flow signal was then added to the state input of ACT, and real-robot experiments were conducted with and without heat-flow input under different visual input conditions. For Towel A with both cameras, heat-flow input increased successful placements from 39% to 57% and reduced incorrect-direction movements from 38% to 0%. Similar improvements were observed for Towel B, which was not included in the training data. These results suggest that contact heat-flow information contributes to moisture-state-dependent sorting-direction selection, while visual information, including that from the hand camera, may support successful placement.